\documentclass[letterpaper, 10 pt, conference]{ieeeconf}  

\IEEEoverridecommandlockouts                              

\usepackage{multirow}
\usepackage{booktabs}
\usepackage{makecell}
\usepackage{adjustbox}
\usepackage{caption}
\usepackage{amssymb}
\usepackage{amsmath}
\usepackage[backend=biber,style=ieee]{biblatex} 
\usepackage{verbatim}

\usepackage{etoolbox}
\patchcmd{\printbibliography}{\clearpage}{}{}{}

\title{\LARGE \bf
Conformal Prediction for Reliable Visual Place Recognition
}

\author{Amanuel S. Gebreyesus, Amr Alkhatib, Stephanie Lowry
\thanks{This work was partially supported by the Wallenberg AI, Autonomous Systems and Software Program (WASP) funded by the Knut and Alice Wallenberg Foundation.}
\thanks{A. S. Gebreyesus, A. Alkhatib and S. Lowry are with the department of Computer Science,
        Örebro University, Örebro, Sweden
        {\tt\small (amanuel.gebreyesus@oru.se; amr.alkhatib@oru.se; stephanie.lowry@oru.se)}}}
        
\begin{document}

\maketitle
\thispagestyle{empty}
\pagestyle{empty}

\begin{abstract}
Robots and autonomous systems need reliable localization for long-term autonomous navigation. Without an understanding of the uncertainty in the localization predictions, a wrong result could lead to failure in the localization and navigation systems. In this paper, we propose a conformal-prediction-based approach to uncertainty quantification for Visual Place Recognition (VPR), image-based localization systems. Conformal prediction is an uncertainty quantification framework that constructs prediction sets of variable size, indicating the uncertainty of the underlying model, while providing a guarantee that a true match is contained within the set with a user-defined confidence level. We evaluate coverage accuracy and characteristics of the retrieved sets by applying the proposed approach to five VPR techniques and five benchmark datasets. Moreover, we show how incorporating uncertainty-aware predictions can offer advantages over another thresholding method and conventional nearest neighbor retrieval method that typically produces top-k predictions with over-confidence.
\vspace{1mm}
\end{abstract}

\begin{keywords}

    Visual Place Recognition, Localization, Conformal Prediction, Uncertainty Quantification
\end{keywords}

\section{INTRODUCTION}

Reliable localization is a fundamental capability for mobile robots and autonomous vehicles, supporting tasks such as navigation, mapping, and long-term autonomy. In mobile robotic applications, failures in localization can lead to severe degradation of performance or unsafe outcomes. Visual Place Recognition (VPR) is a well-established approach to localization that enables robots to determine their location using visual information \cite{Lowry_survey, Masone_survey, Zhang_survey}. However, VPR systems are particularly susceptible to errors arising from changes in the environment between training and deployment. As a result, the deployment of VPR in real-world robotic applications requires not only accurate predictions but also principled uncertainty estimates to assess the reliability of localization decisions and enable safe downstream decision-making in navigation pipelines.

Given a query image, a VPR system compares it against a database of reference images representing the environment and retrieves the most visually similar candidates corresponding to the same place. VPR is a key component in a wide range of applications, e.g., loop closure in simultaneous localization and mapping (SLAM) \cite{FABMAP,BoW,semantic_loop_closure,VAE_loop_closure}, visual-based localization \cite{visual_loc_survey}, and augmented reality \cite{AR_VPR}. 

Most state-of-the-art VPR techniques rely on deep-learning-based visual representations \cite{mixvpr, eigenplaces, cosplace, SALAD, megaloc}. Although such methods have significantly improved recognition performance, their predictions are typically provided as top similarity scores or ranked retrieval results without principled measures of confidence or a formal guarantee on the prediction. In VPR literature, it is common practice to retrieve fixed-size top-$k$ predictions, regardless of the difficulty of the query. As a consequence, the question of how to assess whether a prediction of a place can be reliable remains an open question, particularly in safety-critical applications. This limitation motivates the need for uncertainty-aware VPR systems. 

\begin{figure}[t]
    \centering
    \includegraphics[width=\linewidth]{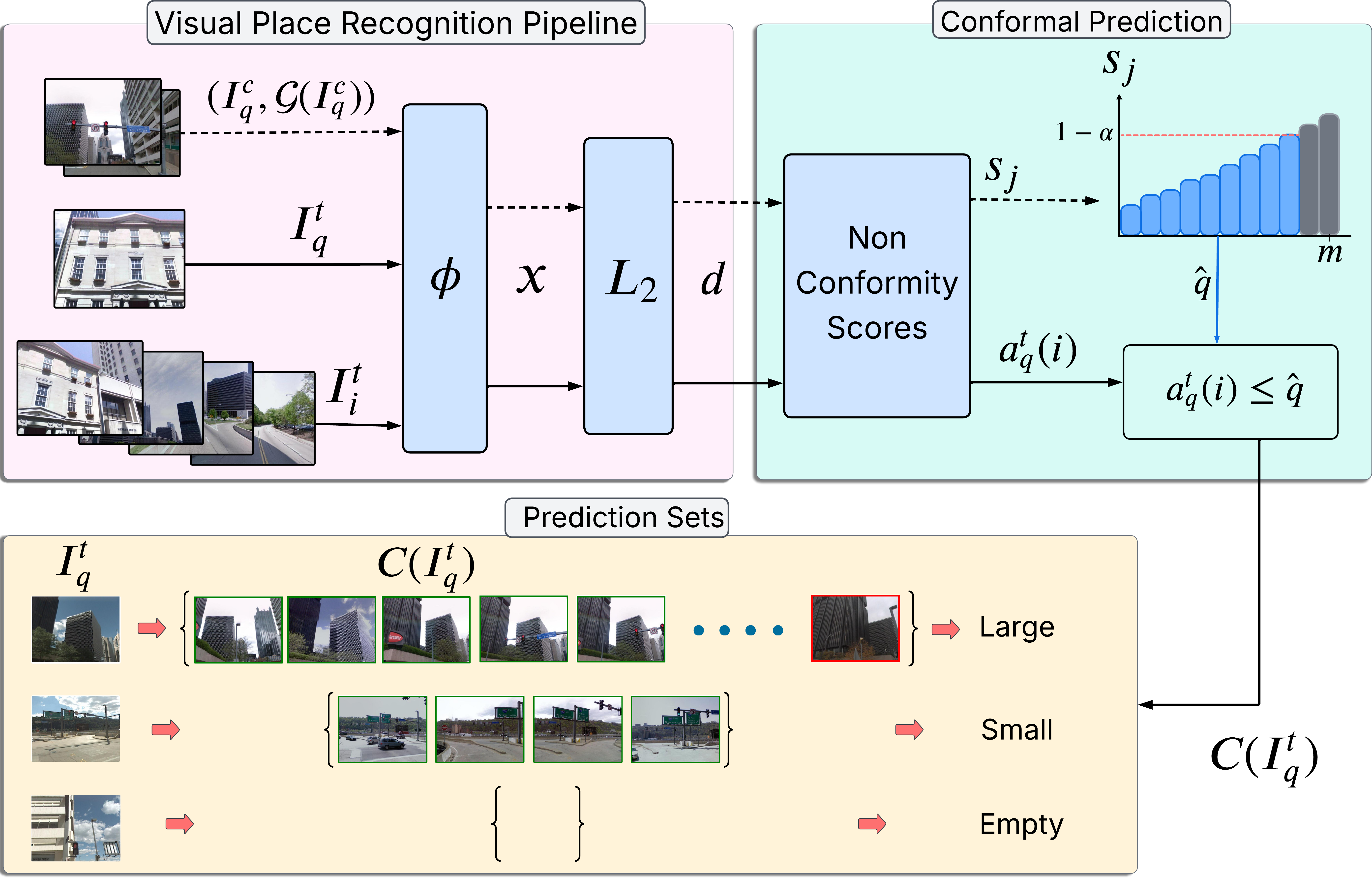}
    \caption{\footnotesize Overview of conformal prediction integrated into VPR. During calibration (dashed line), held-out samples are used to compute nonconformity scores $s_j$. For a user-defined error rate $\alpha$, the calibrated quantile $\hat q$ is used to construct prediction sets at test time. Under exchangeability, the resulting sets satisfy a finite-sample marginal coverage guarantee of at least $1-\alpha$. Their sizes can additionally provide an indication of retrieval ambiguity.}
    \label{fig:block-diagram}
    \vspace{-5mm}
\end{figure}

Additionally, existing research in VPR has focused mainly on learning robust visual representations to improve recognition accuracy under challenging conditions \cite{Masone_survey, Zhang_survey}. Despite significant advances, VPR systems remain vulnerable to environmental variations between training and deployment, including perceptual aliasing, illumination changes, seasonal variations, viewpoint shifts, and dynamic scene elements \cite{Lowry_survey}. These factors often lead to inconsistent performance across environments, which further highlights the importance of incorporating a formal mechanism to quantify uncertainty in VPR systems. 

Uncertainty quantification (UQ) methods have been extensively studied in the broader deep learning literature \cite{review_UQ,survey_UQ}, aiming to characterize aleatoric (data) and epistemic (model) uncertainty \cite{aleatoric_epistemic}. In contrast, uncertainty estimation in VPR has received comparatively limited attention \cite{Zaffar_uncertainty}. In addition, most of the uncertainty quantification methods developed in VPR systems have followed a different approach from those used in deep learning and have focused on post-hoc verification mechanisms. 

According to \cite{Zaffar_uncertainty}, uncertainty estimation methods can be categorized into retrieval-based uncertainty estimation (RUE), data-driven aleatoric uncertainty estimation (DUE), and geometric verification (GV). Various post-prediction methods have been developed to improve reliability \cite{Zaffar_uncertainty,integrity_monitor_mlp,Miller2025ThroughTL}. Other approaches aim to model uncertainty in the learned representations. For example, stochastic image embeddings were used in \cite{BTL} to account for data uncertainty during the retrieval process. Similar probabilistic embedding methods have also been explored in \cite{STUN}.

Despite recent progress, existing uncertainty estimation approaches in VPR generally show some fundamental limitations. Some methods provide heuristic uncertainty signals that may be useful in practice but do not offer formal guarantees and may behave differently across environments. Other approaches employ stochastic or probabilistic representations to model uncertainty, although their outputs are not always calibrated in a way that directly relates predicted uncertainty to empirical error rates. In addition, techniques that rely on post-hoc verification or acceptance-rejection mechanisms assess the plausibility of a retrieved match after prediction, rather than explicitly quantifying predictive uncertainty, which limits the ability of the method to quantify the uncertainties in data and model. 

These limitations motivate the need for uncertainty-aware VPR methods with principled statistical guarantees. To this end, we propose conformal prediction (CP) as a framework for quantifying uncertainty in VPR predictions. CP constructs prediction sets with finite-sample marginal coverage guarantees under the assumption that calibration and test samples are exchangeable, while remaining agnostic to the underlying model and requiring no parametric assumption on the data distribution \cite{gentle_intro_cp}. CP constructs prediction sets that vary in size depending on the uncertainty of the model. In this work, we evaluate CP across multiple VPR methods and datasets under different calibration and test conditions, including settings where the exchangeability assumption is approximately satisfied and settings where distribution shifts may violate it. The following are our contributions:

\begin{enumerate}
    \item We formulate visual place recognition within the conformal prediction framework, providing finite-sample marginal coverage guarantees.
    \item We design a nonconformity scores and evaluate its behavior across multiple VPR methods, datasets, and calibration conditions.
    \item The source code will be available upon acceptance.
\end{enumerate}

\section{RELATED WORK}
\subsection{Visual Place Recognition}
In early works, Visual place recognition methods, e.g., \cite{FABMAP} and \cite{BoW}, used hand-crafted representations such as SIFT \cite{sift} and SURF \cite{surf} to match images. However, since the advent of deep learning, VPR techniques \cite{mixvpr, eigenplaces, cosplace, megaloc} have used learned representations. Although the accuracy and robustness of VPR techniques that employ deep learning have improved substantially, quantifying the uncertainty of their predictions remains a challenging problem. 

Although top-$k$ retrieval is common in VPR, several works have investigated threshold-based decision rules to determine whether retrieved matches should be accepted or rejected. In \cite{at_thresholding}, an auto-tuned thresholding scheme estimates a heuristic global threshold from the distribution of retrieval scores using statistical measures. Similar to our approach, applying such a threshold can result in a variable number of retrieved candidates. We use this method as a comparison to the conformal prediction framework in our experiments. In other work, \cite{adaptive_thresholding} introduced an adaptive thresholding method based on negative Gaussian mixture statistics.

\subsection{Uncertainty Estimation for VPR}
Most uncertainty estimation methods in VPR quantify uncertainty by taking the predicted candidates as input and applying an acceptance-rejection mechanism. In this context, Zaffar et al. \cite{Zaffar_uncertainty} proposed spatial uncertainty estimation (SUE), which leverages the spatial distribution and pose information of the top-ranked reference images to infer the uncertainty of a prediction. In a recent study \cite{Miller2025ThroughTL}, the similarity distribution between the best and the remaining top-ranked candidates was evaluated. In other work, integrity monitoring has been investigated as a complementary strategy, where a Multi-Layer Perceptron \cite{integrity_monitor_mlp} and Support Vector Machine \cite{integrity_monitor_svm} based monitors are trained to assess whether the prediction of a VPR system should be accepted or rejected. Although all of the above methods may improve accuracy, they evaluate uncertainty on the basis of the few top-ranked candidates predicted by the model, which may have limited capacity to rigorously quantify the uncertainty of the model or data.

In \cite{STUN}, probabilistic embeddings are employed with the objective of modeling the aleatoric uncertainty. A teacher-student network is implemented, where the student network learns to produce deterministic embedding supervised by the teacher network, while also learning to estimate the embedding variance.

\subsection{Conformal Prediction}
Conformal prediction is a statistical framework for uncertainty quantification that constructs prediction sets of different sizes with coverage guarantee \cite{gentle_intro_cp, cp_tutorial_vovk, tibshirani2023conformal}. Originally developed by Vovk et al. \cite{vovk_cp}, conformal prediction operates as a model-agnostic wrapper around any predictive algorithm and provides finite-sample guarantees that a true positive lies within the prediction set with a user-defined confidence.

Over the years, conformal prediction has evolved into a family of methods that trade off computational cost and statistical efficiency. Initially, Full Conformal Prediction (FCP) was developed as a transductive approach \cite{gentle_intro_cp}, where each new test point is treated as part of the training data and requires refitting the model for every test instance, leading to a high computational cost. Inductive (Split) Conformal Prediction (ICP), the method used in this work, was first proposed in \cite{InductiveCM}. ICP uses a held-out calibration set to measure the model's performance using nonconformity scores, thereby enabling the calibration of test-time predictions without requiring retraining of the underlying model. Owing to its simplicity and low computational overhead, ICP is a preferred choice for large-scale and deep learning applications. However, the advantages of ICP come at the expense of statistical efficiency, which generally produces larger prediction sets compared to FCP \cite{dist_free_inference}.

To mitigate this loss of efficiency, several methods have been proposed. Cross-Conformal Prediction \cite{ccp_vovk} and CV+/Jackknife+ \cite{cv+_jackknife+} use all data for both model fitting and calibration, while requiring fewer model fits \cite{gentle_intro_cp}. 

Other categories include Adaptive Conformal Prediction (ACP) \cite{ACP, RAPS} and Conformal Risk Control(CRC) \cite{CRC, 2_stage_CRC}, where the former produces prediction sets that better adapt to the difficulty of the input, and the latter provides guarantees with respect to a specified loss function, rather than ensuring marginal coverage. 

In \cite{RCIR}, Conformal Risk Control were used for image retrieval, where a Controller and Adapter setup is used. Based on another heuristic uncertainty estimator, the Controller generates a scale which guides the Adapter to adjust the retrieval set size. However, this Adapter depends on a model that outputs a heuristic uncertainty estimation. In contrast, the method used in our work can be independently applied to any prediction model.

\section{APPROACH}

\subsection{Formalizing VPR}
Let the reference database be $\mathcal{D} = \{I_i\}_{i=1}^N$, where $I_i\in\mathcal{I}$ denotes a reference image in the image space. Given a query image $I_q\in\mathcal{I}$ from an unknown place, the goal of a VPR system is to retrieve the most visually similar reference images corresponding to the same place. A prediction is considered correct if the retrieved image belongs to the ground-truth set $\mathcal{G}(I_q)$.

Modern VPR systems achieve this by first computing global descriptors using a feature extractor $\phi:\mathcal{I}\rightarrow\mathbb{R}^d$, which results in query $x_q=\phi(I_q)$ and reference $x_i=\phi(I_i)$ descriptors. Then, similarity is computed using a distance function; in this work we use the Euclidean distance ($L_2$) $d(x_q,x_i)=||x_q-x_i||_2$.
Finally, using nearest neighbor retrieval (NNR), the top-$k$ reference images are selected $\hat{\mathcal{I}}^{(k)}=\{I_{\pi(1)},\ldots,I_{\pi(k)}\}$, where $\pi=\operatorname{argsort}(d_i)$.

\subsection{Formalizing Conformal Prediction}
Given a desired user-defined error rate $\alpha\in[0,1]$, the goal is to construct prediction sets using conformal prediction that satisfy the marginal coverage guarantee
\begin{equation}
\mathbb{P}\big(\mathcal{C}(I_q^t) \cap \mathcal{G}(I_q^t) \neq \varnothing \big) \geq 1-\alpha
\label{eq:guarantee}
\end{equation}
under the assumption that calibration and test queries are exchangeable, i.e., their joint distribution is invariant to permutations of the samples (e.g., i.i.d. data) \cite{gentle_intro_cp}. We adopt ICP due to its simplicity and low computational overhead, requiring only one-time calibration using data that are unseen during training.

\subsubsection{Neighborhood-Aware Nonconformity Score}
 A \textit{nonconformity} score measures how atypical a candidate reference is for a given query, with larger values indicating lower conformity \cite{cp_tutorial_vovk}. We define a score that combines the visual similarity of an individual candidate with the support provided by neighboring references.

First, the descriptor distances for each query are normalized across the reference database \cite{stat_methods,adaptive_thresholding}. Let
\begin{equation}
\mu_q = \operatorname{median}_{i}\, d(x_q,x_i)
\end{equation}
and
\begin{equation}
\mathrm{MAD}_q =
\operatorname{median}_{i}
\left|d(x_q,x_i)-\mu_q\right|.
\end{equation}
The normalized visual score for reference image $I_i$ is then
\begin{equation}
v_q(i)=
\frac{d(x_q,x_i)-\mu_q}
{1.4826\,\mathrm{MAD}_q}.
\label{eq:visual_score}
\end{equation}

In addition to the visual score of an individual reference image, we additionally evaluate the visual scores of the references surrounding candidate $I_i$. The neighborhood of candidate $i$ is defined as
\begin{equation}
\mathcal{N}(i)=
\{k\in\{1,\ldots,N\}:0<|k-i|\leq R\},
\label{eq:neighborhood}
\end{equation}
where $R$ is the neighborhood radius and the candidate itself is excluded. References closer to candidate $i$ are assigned larger weights according to
\begin{equation}
w_{ik}=
\exp\left(-\frac{|k-i|}{\tau}\right),
\label{eq:neighbor_weight}
\end{equation}
where $\tau$ controls the decay of the weights. The neighborhood score is computed as the distance-weighted mean of the visual scores of the surrounding references:
\begin{equation}
n_q(i)=
\frac{
\sum\limits_{k\in\mathcal{N}(i)}
w_{ik}v_q(k)}
{
\sum\limits_{k\in\mathcal{N}(i)}
w_{ik}}.
\label{eq:neighborhood_score}
\end{equation}

The final nonconformity score combines the visual score of the candidate with its neighborhood score:
\begin{equation}
a_q(i)=
\frac{
\lambda_v v_q(i)+
\lambda_n n_q(i)}
{\lambda_v+\lambda_n},
\label{eq:e11_score}
\end{equation}
where $\lambda_v$ and $\lambda_n$ control the contributions of the visual and neighborhood scores, respectively. Thus, a candidate obtains a lower nonconformity score when both the candidate and its surrounding references have relatively small visual distances to the query.

\subsubsection{Calibration}
Calibration samples are randomly drawn from the dataset, while the rest are used for testing, and are indicated by the superscripts $c$ and $t$, respectively. For each calibration query $\{(I_q^{c,j})\}_{j=1}^m$, we compute the score of its most conforming ground-truth reference:
\begin{equation}
s_j = \min_{I_i \in \mathcal{G}\left(I_q^{c,j}\right)}
a_{q}^{c,j}(i).
\label{eq:nonconf_scores}
\end{equation}
Finally, we compute the $(1-\alpha)$ quantile of the nonconformity scores $\{s_j\}_{j=1}^m$. Following \cite{gentle_intro_cp,tibshirani2023conformal}, to account for the finite calibration set, we use the corrected quantile
\begin{equation}
\hat q =
Q_{\lceil (m+1)(1-\alpha)\rceil/m}
\left(\{s_j\}_{j=1}^{m}\right).
\label{eq:corrected_quantile}
\end{equation}

\subsubsection{Prediction}
For a test query $I_q^t$, the same nonconformity score in Eq.~\eqref{eq:e11_score} is computed for every reference image. The conformal prediction set is defined as
\begin{equation}
\mathcal{C}(I_q^t)=
\{I_i:a_q^t(i)\leq\hat q\}.
\label{eq:prediction_set}
\end{equation}
Thus, all reference images whose nonconformity scores are below the calibrated threshold are included in the prediction set. The objective is that $\mathcal{C}(I_q^t)$ is valid, satisfying Eq.~\eqref{eq:guarantee}, while $|\mathcal{C}(I_q^t)|$ is used as an indication of predictive uncertainty. Smaller sets indicate that fewer reference images satisfy the calibrated criterion, whereas larger sets indicate greater ambiguity in the prediction. The conformal procedure is applied to the distances produced by the underlying VPR model and does not require modification or retraining of the VPR architecture.

\subsection{Formal Validity Guarantees}

Under the standard assumption that calibration and test queries are exchangeable (e.g., i.i.d.), split conformal prediction provides a finite-sample marginal coverage guarantee independently of the specific choice of nonconformity function \cite{cp_tutorial_vovk,vovk_cp}. The role of the nonconformity function is therefore not to determine validity, but rather the informativeness of the resulting prediction sets \cite{LINUSSON2020266}. In our case, the nonconformity function combines the normalized visual distance of a candidate reference image with the weighted visual scores of its surrounding references.

\medskip

\noindent
\textbf{Proposition 1.}
\textit{
Let the calibration queries $\{I_q^{c,j}\}_{j=1}^m$ and the test query $I_q^t$ be exchangeable. Define the calibration nonconformity scores according to Eq.~\eqref{eq:nonconf_scores}, the corrected quantile threshold $\hat q$ according to Eq.~\eqref{eq:corrected_quantile}, and the prediction set according to Eq.~\eqref{eq:prediction_set}. Then, the prediction set satisfies the finite-sample marginal coverage guarantee in Eq.~\eqref{eq:guarantee}.
}

\medskip

\noindent
\textit{Proof.}
Define the test nonconformity score analogously to Eq.~\eqref{eq:nonconf_scores} as
\begin{equation}
s_{m+1}=
\min_{I_i\in\mathcal{G}(I_q^t)}
a_q^t(i).
\end{equation}
Since the calibration and test queries are exchangeable, the nonconformity scores ${s_1,\dots,s_m,s_{m+1}}$ are also exchangeable. By the standard split conformal prediction validity argument based on exchangeability \cite{vovk_cp,gentle_intro_cp}, all $m+1$ rank positions of $s_{m+1}$ among these scores are equally likely. Using the corrected conformal quantile construction from Eq.~\eqref{eq:corrected_quantile}, it follows that
\begin{equation}
\mathbb{P}(s_{m+1}>\hat q)\leq\alpha.
\end{equation}
By definition of the prediction set in Eq.~\eqref{eq:prediction_set},
\begin{equation}
s_{m+1}>\hat q
\iff
\mathcal{C}(I_q^t)\cap\mathcal{G}(I_q^t)=\varnothing.
\end{equation}
Hence,
\begin{equation}
\mathbb{P}\left(
\mathcal{C}(I_q^t)\cap\mathcal{G}(I_q^t)=\varnothing
\right)\leq\alpha.
\end{equation}
Equivalently,
\begin{equation}
\mathbb{P}\left(
\mathcal{C}(I_q^t)\cap\mathcal{G}(I_q^t)\neq\varnothing
\right)\geq1-\alpha,
\end{equation}
which establishes the marginal coverage guarantee defined in Eq.~\eqref{eq:guarantee}.

The above guarantee is marginal and relies on the exchangeability assumption between calibration and test queries. Consequently, empirical coverage may deviate from the nominal target when this assumption does not hold.

\section{EXPERIMENTAL SETUP}
\subsection{VPR Methods and Datasets}
We evaluate the proposed approach across five VPR techniques: CosPlace \cite{cosplace}, EigenPlaces \cite{eigenplaces}, MegaLoc \cite{megaloc}, MixVPR \cite{mixvpr} and SALAD \cite{SALAD}. Experiments are conducted on different datasets representing diverse environments and challenges: Nordland \cite{nordland}, Pittsburgh-250k \cite{pitts_250k}, St. Lucia \cite{st_lucia}, SVOX \cite{svox} and Tokyo24/7 \cite{tokyo247}. All VPR techniques' computations across all the datasets are done using the code provided by \cite{eigenplaces}.

\subsection{Evaluation Metrics}
Evaluation of conformal prediction \cite{gentle_intro_cp} differs from standard VPR metrics \cite{Zaffar2020VPRBenchAO}. Evaluation of conformal prediction assess both statistical validity and uncertainty estimation. Traditional VPR metrics such as Recall@N assume a fixed number of retrieved candidates and evaluate ranking accuracy. In contrast, conformal prediction produces variable-sized sets calibrated to achieve a target coverage level. Therefore, metrics that assume fixed-sized prediction are not used and hence conformal prediction is not compared with NNR and other uncertainty estimation methods in VPR. Instead, we compare conformal prediction with a method from \cite{at_thresholding} that, same as in CP, produces prediction sets by threshold selection method.

\subsubsection{Coverage Accuracy}
We measure coverage accuracy, defined as
\vspace{-2mm}
\begin{equation}
    \mathrm{CA} = \frac{1}{n} \sum_{j=1}^{n} 
    \mathbf{1}\!\left( 
    \mathcal{C}(I_q^{j}) \cap \mathcal{G}(I_q^{j}) \neq \varnothing 
    \right)
    \label{eq:coverage_accuracy}
\end{equation}

where $n$ denotes the number of test queries. Coverage Accuracy (\textbf{CA}) evaluates whether the marginal coverage guarantee $1 - \alpha$ is achieved in practice. $\mathrm{CA} \in [0, 1]$ computes the rate of prediction sets that include a true-positive and is reported as a percentage in table \ref{tab:coverage_accuracy}.

\subsubsection{Prediction Set Size}
The size of the prediction sets can be interpreted as a proxy for the model's predictive uncertainty. We compute Average Set Size (\textbf{ASS}) of the techniques across all the datasets:
\vspace{-1mm}
\begin{equation}
    \mathrm{ASS} = \frac{1}{n} \sum_{j=1}^{n}
    |\mathcal{C}(I_q^j)|
    \label{eq:ass}
\end{equation}

Smaller sets indicate higher retrieval confidence and better model discrimination.

\subsection{Auto-Tuned Thresholding Baseline}

For comparison, we use a heuristic thresholding baseline motivated by the auto-tuned thresholding approach in \cite{at_thresholding}. To ensure a consistent comparison with CP, the threshold is estimated using the same calibration queries used for conformal calibration. Let
$\mathcal{S}=\{d(x_q^c,x_i^c)\}$ denote the distances between the calibration queries and all reference images. A global threshold $\theta$ is estimated using the median
$\mu=\operatorname{median}(\mathcal{S})$ and the robust estimate of scale

\begin{equation}
\sigma = \frac{\operatorname{median}(|\mathcal{S}-\mu|)}{0.675}.
\end{equation}

Assuming a Gaussian distribution, the threshold is computed as
\begin{equation}
\theta = \mu + \sigma \cdot z_f,
\end{equation}
where $z_f$ denotes the $f$-quantile of the standard normal distribution and $f$ is a user-defined quantile. The threshold is then kept fixed for all test queries, with the prediction set defined as

\begin{equation}
\mathcal{C}_{\mathrm{AT}}(I_q^t)
=
\{I_i : d(x_q^t,x_i)\leq \theta\}.
\end{equation}

\begin{table}[t]
\centering
\caption{\footnotesize Coverage accuracy (\%) of all techniques across all datasets using CP \& AT. For $\alpha = 0.1$, CP closely matches or exceeds the expected coverage guarantee, while AT exhibits variable coverage.}
\label{tab:coverage_accuracy}
\renewcommand{\arraystretch}{1.2}
\setlength{\tabcolsep}{1.5pt}
\begin{tabular}{|l| cc|cc|cc|cc|cc|}
\hline
\multirow{2}{*}{\textbf{Method}}
& \multicolumn{2}{c|}{\textbf{Nordland}}
& \multicolumn{2}{c|}{\textbf{Pittsburgh}}
& \multicolumn{2}{c|}{\textbf{St Lucia}}
& \multicolumn{2}{c|}{\textbf{SVOX}}
& \multicolumn{2}{c|}{\textbf{Tokyo}} \\

\cline{2-11}
& CP & AT & CP & AT & CP & AT & CP & AT & CP & AT \\
\hline

CosPlace  & 90 & 34 & 89 & 100 & 92 & 99 & 90 & 98 & 90 & 97 \\

EigenPlaces & 90 & 46 & 90 & 100 & 90 & 99 & 89 & 99 & 89 & 95 \\

MegaLoc & 90 & 96 & 89 & 100 & 92 & 100 & 89 & 99 & 91 & 99 \\

MixVPR & 90 & 55 & 90 & 99 & 89 & 100 & 90 & 98 & 91 & 87 \\

SALAD & 90 & 64 & 90 & 100 & 92 & 100 & 90 & 98 & 93 & 99 \\

\hline
\end{tabular}
\vspace{-5mm}
\end{table}

\subsection{Implementation Details}
For all of the VPR techniques used in the experiments, we chose the backbone and descriptor size recommended by the original authors to ensure strong baseline performance. For conformal prediction parameters, we set $\alpha\!=\!0.1$ ( confidence level $= 90\%$), and calibration split ratio of 0.3 (30\% of data used for calibration), unless specified otherwise. The nonconformity score parameters used are: $\lambda_v = \lambda_n=1$, $R=3$ and $\tau=2$.

\subsection{Configuration}
Descriptor extraction are performed on NVIDIA A40 GPUs. To perform conformal prediction on precomputed descriptors and distances requires low computational over-head and was run on a laptop CPU, Intel$^{\text{\textregistered}}$ Core™ i9-14900HX.

\section{RESULTS AND DISCUSSION}

We evaluate conformal prediction from two complementary perspectives: (i) statistical validity through empirical coverage and (ii) uncertainty characterization through prediction set sizes. We further analyze the sensitivity of the method to the error rate $\alpha$, and approximate calibration. In addition, for comparison, conformal prediction is compared with the threshold selection method from \cite{at_thresholding}. Experiments are run multiple times with no variation in results.

\subsection{Prediction Evaluation}
\subsubsection{Coverage Behavior}
Table \ref{tab:coverage_accuracy} reports the empirical coverage accuracy for conformal prediction (CP) and auto-tuned thresholding (AT) across all datasets and VPR architectures. In all experiments, empirical coverage of CP closely matches or exceeds the target level of 90\%, confirming that the conformal framework achieves its finite-sample marginal guarantee in the VPR setting. Importantly, coverage remains stable across datasets of varying difficulty, which indicates that conformal calibration successfully compensates for performance variability by adapting the prediction set size.

In contrast, the coverage accuracy of AT shows variability in performance. Although AT achieves very high coverage in several cases, reaching nearly 100\% on Pittsburgh, St Lucia, and SVOX, its performance deteriorates considerably in Nordland (high perceptual aliasing). Consequently, AT doesn't provide a coverage guarantee. This arises because AT chooses a threshold from a heuristic distributional model and it has no mechanism to control coverage target.

\begin{table}[t]
\centering
\caption{\footnotesize Prediction set sizes of all techniques across all datasets for CP and AT. While CP shows relation between set size and challenge in the environment, AT doesn't exhibit this relationship.}
\label{tab:pred_set_sizes}
\renewcommand{\arraystretch}{1.2}
\setlength{\tabcolsep}{1.5pt}

\begin{tabular}{|l| cc|cc|cc|cc|cc|}
\hline
\multirow{2}{*}{\textbf{Method}}
& \multicolumn{2}{c|}{\textbf{Nordland}}
& \multicolumn{2}{c|}{\textbf{Pittsburgh}}
& \multicolumn{2}{c|}{\textbf{St Lucia}}
& \multicolumn{2}{c|}{\textbf{SVOX }}
& \multicolumn{2}{c|}{\textbf{Tokyo }} \\
\cline{2-11}
& CP & AT & CP & AT & CP & AT & CP & AT & CP & AT \\
\hline

CosPlace & 119 & 2 & 22 & 589 & 8 & 6 & 9 & 114 & 42 & 128 \\

EigenPlaces & 100 & 3 & 19 & 259 & 7 & 6 & 5 & 56 & 16 & 47\\

MegaLoc   & 9 & 13 & 9 & 261 & 7 & 11 & 9 & 156 & 10 & 117 \\

MixVPR & 94 & 7 & 16  & 259 & 5 & 7 & 5  & 64 & 42  & 31 \\

SALAD & 52 & 2 & 8  & 302 & 7  & 7 & 13 & 65 & 11  & 128 \\

\hline
\end{tabular}
\vspace{-5mm}
\end{table}

\subsubsection{Uncertainty Characterization via Set Size}
Table \ref{tab:pred_set_sizes} summarizes the Average Set Size (ASS) obtained by both AT and CP. For AT, small prediction sets are produced even in challenging datasets such as Nordland (even though accuracy was low), while comparable set sizes are observed in less challenging environments such as St Lucia. Consequently, the prediction set size generated by AT does not exhibit a clear relationship with environmental difficulty. This makes the interpretation of set size in AT a less principled measure of uncertainty. In addition, AT achieves higher accuracy by constructing relatively larger prediction sets, with the exception of St Lucia. In the following paragraphs, we discuss how prediction set size in CP can provide meaningful information about uncertainty in VPR.

\textbf{Large prediction sets} are constructed when the model has ambiguity in its predictions. This typically occurs in visually ambiguous environments that exhibit challenges such as perceptual aliasing. In such cases, conformal prediction reveals an ambiguity that fixed-$k$ retrieval would otherwise fail to identify.

In table \ref{tab:pred_set_sizes}, a clear trend emerges across datasets. In more challenging environments, average set sizes increase substantially (e.g., in Nordland except for MegaLoc). This behavior is consistent with the intuition that challenges such as perceptual aliasing reduce descriptor discriminability, requiring larger sets to maintain coverage. Conversely, in datasets such as St Lucia and SVOX, prediction sets are compact, indicating confident and well-separated matches.

\begin{figure}[t]
    \centering
    \includegraphics[width=8cm, height=3.3cm]{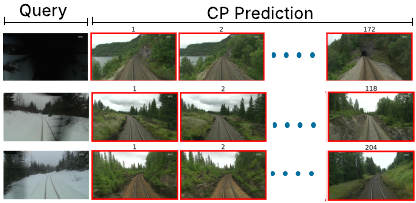}
    \caption{\footnotesize Examples of large prediction sets from CP in Nordland, where best-20 retrieval resulted in incorrect predictions. Large sets typically arise for visually ambiguous or generic places, where the underlying VPR model assigns similar matching scores to many places.}
    \label{fig:large_sets}
    \vspace{-5mm}
\end{figure}

Overall, prediction set sizes provide insight into both per-query uncertainty and global model suitability for a given environment. Persistent large sets suggest that the VPR representation provides limited discrimination in that environment, whereas occasional large sets identify localized ambiguity. Fig.~\ref{fig:large_sets} shows an example where NNR produced wrong matches (best-20) and conformal prediction constructs large prediction sets indicating the ambiguity of the model. On these examples, certain parts of the query images are occluded.

\textbf{Empty prediction sets} occur when no reference image satisfies the calibrated threshold. Such cases correspond to queries for which the model assigns low similarity to all references. From a deployment perspective, empty sets provide an explicit rejection mechanism, signaling insufficient confidence rather than forcing an incorrect match.

\begin{figure}[t]
    \centering
    \includegraphics[width=8.5cm, height=3.5cm]{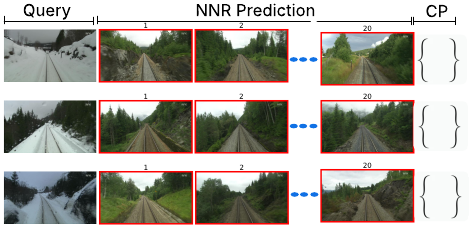}
    \caption{\footnotesize Examples of empty set predictions from CP in Nordland, where best-20 retrieval resulted in incorrect predictions. An empty set indicates that, according to the chosen VPR model and calibrated threshold, none of the reference images provides a sufficiently conforming match to the query.}
    \label{fig:empty_sets}
    \vspace{-3mm}
\end{figure}

Fig.~\ref{fig:empty_sets} illustrates cases where nearest neighbor retrieval produces incorrect matches, whereas conformal prediction outputs an empty set. In such scenarios, the descriptor distances of all references exceed the calibrated threshold. This behavior highlights a key advantage of conformal prediction: instead of committing to a potentially incorrect localization, the system explicitly signals uncertainty. 


\subsection{Further Studies}
\subsubsection{Error Rate $\alpha$ }
\begin{figure*}[t]
    \centering
    \includegraphics[width=18cm, height=7.8cm]{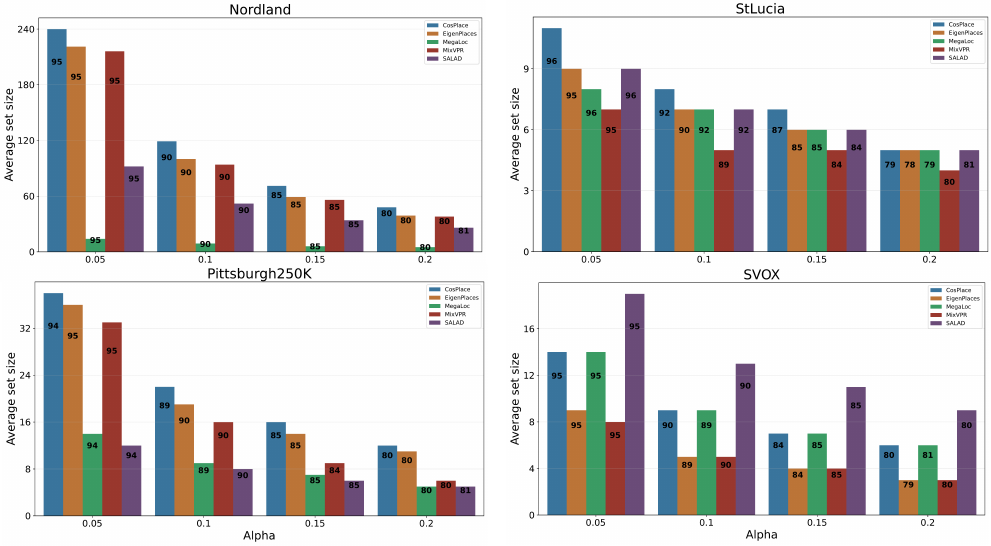}
    \caption{\footnotesize Relation between Average Set Size (ASS), and different $\alpha$ levels. The corresponding Coverage Accuracies (CA) are annotated on each bar. Generally as the the user defined $\alpha$ increases, ASS decreases. Furthermore, CA always closely matches or exceeds the target confidence level.}
    \label{fig:acc_vs_alpha}
    \vspace{-4mm}
\end{figure*}

The error rate $\alpha$ controls the target coverage level and, consequently, the size of the conformal prediction sets. Four values of $\alpha$ are evaluated on four datasets, as shown in Fig.~\ref{fig:acc_vs_alpha}. The bars report the ASS, while the corresponding CA is indicated for each experiment.

Across the datasets and VPR techniques, increasing $\alpha$ (i.e., decreasing target coverage $1-\alpha$) generally reduces the average prediction set size. This illustrates the expected trade-off between coverage and set efficiency: a higher target coverage generally requires more candidate references to be included in the prediction set, whereas accepting a larger error rate allows more compact sets. Empirical coverage generally matches closely to the corresponding target level.

The results also show differences in set size across VPR techniques and datasets. For the same coverage level, some techniques perform better by producing smaller prediction sets than others. For example, MegaLoc produces compact sets on Nordland across the evaluated values of $\alpha$, whereas CosPlace, EigenPlaces, and MixVPR require substantially larger sets to achieve similar coverage. These differences indicate that the choice of the underlying VPR representation strongly affects the size of the resulting conformal prediction sets. Across datasets, generally larger prediction sets are produced on Nordland and smaller sets on St Lucia, suggesting that the prediction task under the evaluated techniques is more ambiguous in Nordland and comparatively easier on St Lucia.

In general, $\alpha$ provides a direct mechanism for controlling the trade-off between the desired coverage level and prediction set size, while the resulting ASS additionally reflects differences in retrieval ambiguity across VPR methods and environments.

\begin{table}[h]
\centering
\caption{\footnotesize CA and ASS for reference-only calibration. Nordland and Tokyo24/7 exhibit pronounced appearance differences between reference and query images, making the exchangeability assumption less plausible than in the other evaluated datasets.}
\label{tab:ca_ass_ref_calib}
\renewcommand{\arraystretch}{1.2}
\setlength{\tabcolsep}{1.5pt}

\begin{tabular}{|l| cc|cc|cc|cc|cc|}
\hline
\multirow{2}{*}{\textbf{Method}}
& \multicolumn{2}{c|}{\textbf{Nordland}}
& \multicolumn{2}{c|}{\textbf{Pittsburgh}}
& \multicolumn{2}{c|}{\textbf{St Lucia}}
& \multicolumn{2}{c|}{\textbf{SVOX}}
& \multicolumn{2}{c|}{\textbf{Tokyo}} \\
\cline{2-11}
& CA & ASS & CA & ASS & CA & ASS & CA & ASS & CA & ASS\\
\hline

CosPlace    & 86 & 79 & 94 & 34 & 94 &9  & 98 & 29  & 89 & 38 \\

EigenPlaces & 83 & 47 & 91 & 21 & 95 & 8  & 98 & 19  & 77 & 8 \\

MegaLoc     & 79 & 5 & 89 & 8 & 92 & 7  & 98 & 21  & 88 & 9 \\

MixVPR      & 84 & 52 & 88 & 12 & 97 & 7  & 97 & 16  & 58 & 2 \\

SALAD       & 76 & 21 & 94 & 10 & 97 & 9  & 98 & 36  & 90 & 10 \\

\hline
\end{tabular}
\vspace{-3mm}
\end{table}

\subsubsection{Reference-Only Calibration}

To address the feasibility of calibration in practical applications, where query images are not available prior to deployment, we investigate a \textbf{reference-only calibration} strategy. Let $\{(I_i^{c,j})\}_{j=1}^m$ denote a randomly sampled subset of reference images and let $\mathcal{G}(I_i^c)$ denote the set of reference images within a predefined spatial radius $r$ of $I_i^c$. For each $I_i^c$, the calibration score is computed as
\vspace{-1mm}
\begin{equation}
s_j=\min_{I_i \in \mathcal{G}(I_i^{c,j})} a_{i}^{c,j}(i).
\end{equation}

The conformal threshold $\hat{q}$ is then obtained from the empirical quantile of the calibration scores as described in Section III, and prediction sets for test queries are constructed using Eq.(\ref{eq:prediction_set}).

Conformal prediction provides valid coverage guarantees only when the calibration and test samples can reasonably be regarded as exchangeable. Several VPR datasets used in this work exhibit substantial distribution shifts between reference and query images. For e.g., Nordland has queries from winter and references from summer times, while Tokyo24/7 contains day- and night-time queries but only daytime reference images. Such differences make the exchangeability assumption difficult to justify. The proposed reference-only calibration is evaluated on all datasets, even with those that violate the exchangeability between calibration and test. Table \ref{tab:ca_ass_ref_calib} reports the resulting coverage accuracy and average set size, illustrating both the feasibility of reference-only calibration under the exchangeability assumption and the degradation that occurs when the assumption is violated. In the scenarios where the assumption was not violated, conformal prediction achieves strong performance. In contrast, performance deteriorates on Nordland and Tokyo24/7, where the mismatch between calibration and test distributions violates the exchangeability assumption.

\section{CONCLUSIONS AND FUTURE WORK}
Quantifying uncertainty is an important requirement for safe and reliable localization and navigation in robotics. In this work, we investigated the use of conformal prediction as an uncertainty quantification framework for visual place recognition. Conformal prediction constructs prediction sets with a finite-sample marginal coverage guarantee that a true match is contained in the set with a user-defined error rate under the assumption of exchangeability.

In addition, conformal prediction can provide a practical mechanism for decision-making in real-time VPR systems. At runtime, a robot obtains a prediction set of candidate reference images rather than a single match. And the set size can be used to get sense of uncertainty; small sets indicate confident localization, while large sets indicate ambiguity where additional evidence may be required before committing to a decision. In the extreme case of empty sets, the system explicitly rejects the localization prediction.

From this perspective, large prediction sets, such as those observed for challenging datasets (e.g., CosPlace on Nordland), have a concrete operational interpretation. They indicate regions where the retrieval model cannot reliably distinguish between multiple candidate places. This behavior is useful in practice, as it indicates uncertainty to specific queries and exposes ambiguity that is not represented by fixed-top-$k$ retrieval.

In all experiments, the coverage accuracy closely matches or exceeds the specified target coverage level. Furthermore, using prediction set size, we showed how it can be used as an insight into the uncertainty of the VPR model, both at the level of individual predictions and in terms of overall performance within a given environment. Through examples of empty prediction sets and large prediction sets, we demonstrated scenarios in which a fixed-$k$ nearest-neighbor retrieval may produce an incorrect match, whereas conformal prediction appropriately signals uncertainty.  

Another practical advantage of conformal prediction is its simplicity of implementation. The method can be applied to existing VPR systems, requiring only a calibration stage using data that are exchangeable with the test data. In addition, we compared conformal prediction against a heuristic thresholding strategy in VPR, showing that conformal prediction provides a more principled mechanism for controlling coverage and signals prediction uncertainty.

For future work, an important direction is to investigate how conformal prediction can be integrated with mechanisms that detect changes between calibration and test distributions, triggering re-calibration when exchangeability violation is detected. 






\section*{ACKNOWLEDGMENT}
The descriptor computations of all datasets using the techniques were enabled by computational resources provided by the National Academic Infrastructure for Supercomputing in Sweden (NAISS), funded by the Swedish Research Council.




\printbibliography 




\end{document}